\documentclass[letterpaper, 10 pt, conference]{ieeeconf}  

\IEEEoverridecommandlockouts                              

\usepackage{booktabs}
\usepackage{cite}
\usepackage{amsmath,amssymb,amsfonts}
\usepackage{algorithmic}
\usepackage{graphicx}
\usepackage{dblfloatfix} 
\usepackage{textcomp}
\usepackage{xcolor}
\usepackage[utf8]{inputenc}
\usepackage{url}
\usepackage{placeins}
\usepackage{caption}

\title{\LARGE \bf
Z-Twin: From Anatomy Atlas to Physics Simulation of the Human Body\\
Contracting Soft-Tissue Muscles Produce Functional Movement
}

\author{Tim Unger$^{1}$ and R. James Cotton$^{2}$
\thanks{$^{1}$Therapy Science Lab, Lake Lucerne Institute (LLUI), Vitznau, Switzerland, and RELab, ETH Zurich, Switzerland
{\tt\small tim.unger@llui.org}}%
\thanks{$^{2}$Shirley Ryan AbilityLab, Department of Physical Medicine and Rehabilitation, and Department of Biomedical
Engineering, Northwestern University, Chicago, IL, USA}%
}

\begin{document}

\bstctlcite{IEEEexample:BSTcontrol}
\maketitle
\thispagestyle{empty}
\pagestyle{empty}

\begin{abstract}
Human digital twins require models in which anatomical structures relate to physical function. We propose an
anatomy-first approach that starts from an open anatomical atlas (Z-Anatomy) and progressively gives its
structures mechanical function. As a proof of concept, we implement a GPU-accelerated, volumetric, physics-based
finite element (FEM) model of both lower limbs. Hill-type muscle forces act as fibre-direction stress in its soft-tissue
elements and reach the bones through them, so that force transmission and muscle deformation are coupled.
The model is driven either kinematically, with prescribed joint motion, or by its muscles, activated by a
reinforcement-learning policy trained on a fast simplified version of the model and applied unchanged to the
volumetric body. In kinematic walking the tissue mesh stays intact (at most 3 inverted elements per muscle,
attachment gaps $\le$ 1.4\,mm). In muscle-driven walking, the volumetric model walks 4.9\,m in 7\,s without falling at
111 steps/min (reference 109), tracking hip, knee and ankle within 8.5, 8.6 and 9.0$^\circ$ RMSE. Simulation takes
4.6--16\,min per simulated second on one GPU. This work demonstrates the feasibility of an anatomy-first concept for
digital twins, a first step towards anchoring physics-based models from different fields of human physiology to the
same anatomical structures, so that they can be combined into one harmonised, modular digital twin.
\end{abstract}

\section{INTRODUCTION}

Human digital twins aim to connect observations of an individual to simulations of their structure and function \cite{laubenbacher_digital_2024}. This requires computational models that relate anatomical structures and physiological processes to observable behaviour. Such models exist for many physiological systems, but each is developed for its own question, at its own level of abstraction and under its own assumptions, and combining them into one consistent model of a person remains a challenge \cite{hunter_vision_2010}.

We propose an anatomy-first approach that begins with an existing anatomical atlas and progressively gives selected structures mechanical or physiological function. The atlas serves as a common reference for linking measurements and functional models: models of different tissues and physiological systems are developed around the same identifiable structures and their anatomical relationships, with interactions introduced as those models mature. We use the open-source Z-Anatomy atlas, which builds on BodyParts3D and represents structures from multiple anatomical systems in a common spatial reference \cite{noauthor_z-anatomymodels--human-anatomy_nodate,mitsuhashi_bodyparts3d_2009}. Personalisation would require adapting the atlas geometry, for example by atlas-based registration to subject-specific imaging, which has been used to estimate individual muscle paths \cite{scheys_atlas-based_2009}, and estimating the parameters that govern an individual's function.

The musculoskeletal system is the natural starting point to turn a static atlas into a dynamic, physics-simulated twin: muscles are the actuators that move the body. Movement is also observable: markerless motion capture and dynamic body scanning record it as sequences of three-dimensional surface meshes \cite{velasquez_mamma_2026,parrilla_move_2019}, constraining skeletal motion and tissue deformation. Inferring the internal forces additionally requires assumptions about how muscles generate, transmit and share force \cite{de_groote_evaluation_2016}; an anatomy-first simulation makes these assumptions explicit by tying them to specific anatomical structures.

\begin{figure*}[htp]
  \centering
  \includegraphics[width=\textwidth]{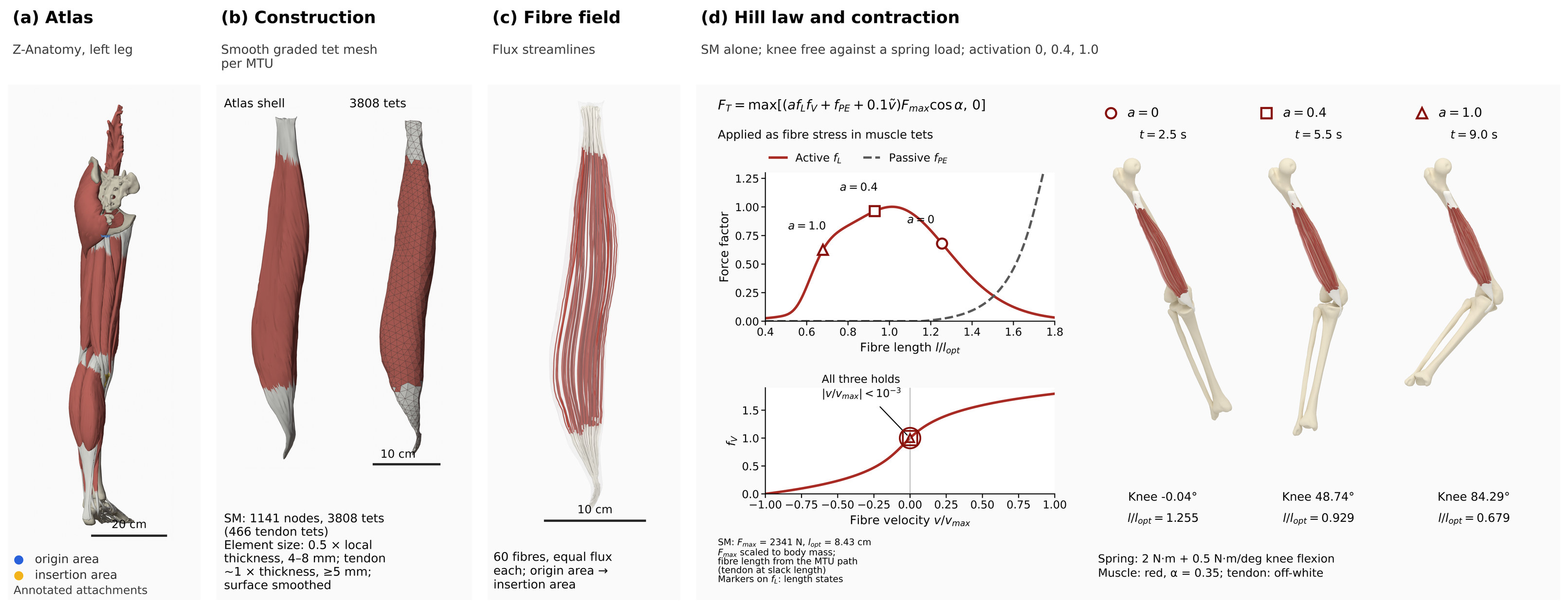}
  \caption{From atlas to simulation model, shown for one muscle--tendon unit (MTU), semimembranosus. (a) Atlas surfaces with the
  annotated origin and insertion areas. (b) Smooth MTU surface and graded tetrahedral mesh with the tendon label. (c) Fibres:
  streamlines of a uniform-flux field. (d) One Hill law per MTU acting as fibre stress; alone on the skeleton at activation 0, 0.4
  and 1.0, the MTU shortens, bulges and moves its joint against a spring load.}
  \label{fig:modelling-workflow}
\end{figure*}

Transforming volumetric atlas geometry into a moving model requires combining two fields that so far have mostly been developed separately. On one side, musculoskeletal models with line actuators, driven by optimal control or reinforcement learning, generate functional movements such as walking, running and reaching \cite{rajagopal_full_2016,caggiano_myosuite_2022}, where each muscle is a force along a path, without volume, deformation or contact with neighbouring tissue. On the other side, volumetric muscle models capture shape change and fibre architecture \cite{blemker_three-dimensional_2005}, coupled finite-element (FEM) and multibody methods resolve the interaction between deformable tissue and the skeleton \cite{lloyd_artisynth_2012}, and active volumetric contraction has been used to drive isolated joints \cite{feng_development_2025}. Computational advances, such as GPU-accelerated physics engines \cite{noauthor_newton-physicsnewton_nodate,chen_vertex_2024}, now make it possible to merge the two fields. To our knowledge, however, no model yet joins them by transmitting muscle force to the skeleton through the soft-tissue elements themselves, coupling force transmission with tissue deformation, while a learned controller reproduces observed functional movement such as gait at feasible computational cost. This combination is the gap we address.

In this work, we build such a model from Z-Anatomy: a GPU-accelerated, volumetric finite-element model of both lower limbs in which muscles and skeleton are coupled in both directions. Muscle contraction moves the bones through the deforming tissue, and the moving bones in turn deform and load the muscles. The model can follow prescribed motion or be driven by its own muscles under a learned controller that imitates observed movement.

Such a model exposes what soft tissue adds to muscle function and line actuators cannot represent: force shared between neighbouring muscles through aponeuroses, fascia and contact \cite{huijing_epimuscular_2009}, bulging, 3D fibre architecture and deformation-dependent moment arms. With tissue, skeleton and environment in one physics engine, it can also stabilise bone motion estimated from surface observations and integrate devices that load soft tissue, such as prosthetic sockets, orthoses and exoskeletons, into the simulation. It forms the first functional layer of an anatomy-based twin, onto which further tissues and physiological systems can be added.

We contribute (1) an anatomy-to-simulation workflow that turns atlas structures into a simulation-ready volumetric model; (2) muscles that act as fibre stress in their own tissue, so their force reaches the bones only through deforming, contacting soft tissue; and (3) learned control: a policy trained on a fast simplified model reproduces observed gait on the volumetric body without retraining. Together, they establish the feasibility of the anatomy-to-simulation workflow and lay the basis for further work on personalisation, computational performance and validation of tissue-level predictions.

\section{METHODS}

\subsection{Overview}
\begin{figure*}[htp]
  \centering
  \includegraphics[width=\textwidth]{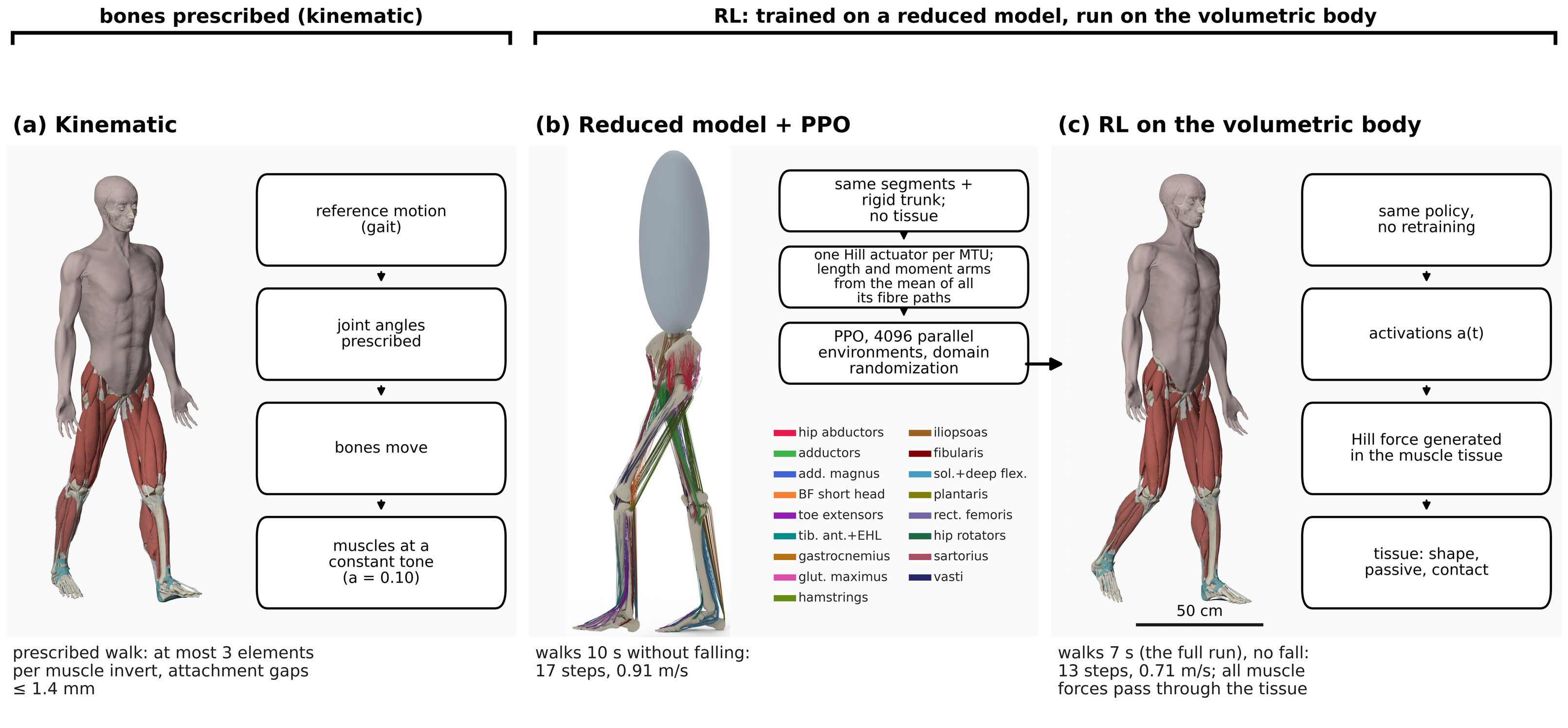}
  \caption{Control. (a) Kinematic: prescribed joints, muscles at constant tone. (b) Reduced model: one line actuator per MTU, its length
  the mean of the volumetric fibre paths, trained with PPO (Proximal Policy Optimization \cite{schulman_proximal_2017}). (c) The same
  policy on the volumetric body, all muscle forces transmitted through the tissue.}
  \label{fig:control-workflow}
\end{figure*}

Fig.~\ref{fig:modelling-workflow} and Fig.~\ref{fig:control-workflow} summarise the method. Starting from the Z-Anatomy atlas \cite{noauthor_z-anatomymodels--human-anatomy_nodate}, we mesh each muscle--tendon unit with tetrahedra and compute its fibre field as a flow from its origin attachment area to its insertion attachment area; muscles and tendons are finite-element bodies, bones are rigid. Each muscle's Hill-type force acts as stress along its fibres, so muscle force reaches the bones through the tissue. The model is simulated in NVIDIA Newton with the GPU-accelerated vertex block descent (VBD) solver \cite{noauthor_newton-physicsnewton_nodate,chen_vertex_2024} and driven in one of two modes (Sec.~\ref{sec:control}): kinematic, with the bones following prescribed joint angles while the soft tissue deforms and is kept taut by a constant, non-physiological tone (activation 0.10); or muscle-driven (kinetic), with the muscles activated by a reinforcement-learning (RL) policy. The policy is trained on a reduced model of the same body (rigid bones and one Hill-type line actuator per muscle with the same parameters, its muscle gains and passive joint properties calibrated against the volumetric model), simulated with MuJoCo \cite{todorov_mujoco_2012} via Newton's MuJoCo Warp backend, and applied unchanged to the volumetric model. We evaluate computational cost, model health during simulation, gait kinematics against the reference, and how force transmission through the soft tissue of the muscle-driven volumetric model differs from the line actuators of the reduced model.

\subsection{Modelling}
\paragraph{Anatomy and scope}
Z-Anatomy \cite{noauthor_z-anatomymodels--human-anatomy_nodate} represents a male body. We simulate the pelvis and both legs; the upper body is included as one rigid body with mass on a lumbar joint. The left leg is built from the atlas and mirrored to form the right. Each side has 40 muscle--tendon units (MTUs) and 12 sheets (retinacula, tendon sheaths, plantar aponeurosis, crural fascia), and its bones are grouped into rigid segments; Table~\ref{tab:tissues} lists how each tissue class is modelled. Joint degrees of freedom are defined as rotations about joint axes rather than emerging from the soft tissue.

\paragraph{MTU attachments}
Origin and insertion areas on the bone were taken from the atlas's attachment markers. On the atlas surface
of every MTU we manually corrected them and annotated missing regions. For muscles where the muscular insertions of the atlas were along the whole muscle belly (many of the lower leg muscles), the attachment regions were adjusted by only using 30\% of the attachment area on the proximal side. The annotation is lightly smoothed,
holes enclosed by an area are filled, and small notches between patches are closed.

\paragraph{FEM construction}
Each MTU is a smooth closed surface fitted to the atlas and trimmed at its two attachment ends, then filled with tetrahedra by a constrained Delaunay mesher. Elements take the atlas muscle or tendon label of their nearest surface vertex. Every node of an end face is bonded to the bone on which that end inserts. Where the atlas models a tendon as a separate body shared by several muscles (the Achilles tendon of the triceps surae), the tendon is its own finite-element body and the muscles are tied to it in the same way.

\paragraph{Fibre direction}
The contraction direction is determined by a flux field from attachment to attachment on each MTU's elements: uniform inflow over the origin end face $\Gamma_o$, uniform outflow over the insertion end face $\Gamma_i$ and no flux through the free surface. It is solved with lowest-order Raviart--Thomas elements, so the field is constant per element and the flux through every cross-section equals the total $Q$. With $\boldsymbol\phi_e$ the flux density in element $e$, its fibre direction is $\mathbf d_e=\boldsymbol\phi_e/\lVert\boldsymbol\phi_e\rVert$. Fibres (Fig.~\ref{fig:modelling-workflow}c) are streamlines traced exactly through the element-wise field from seeds sampled uniformly by area on $\Gamma_o$, so each fibre represents an equal share of the flux.

\paragraph{Muscle force}
Each MTU has one lumped Hill-type law that gives its force $F_T$ along the tendon; it is evaluated identically in the reduced and the volumetric model. The controller outputs an excitation $u\in[0,1]$ per muscle, which the activation $a$ follows with first-order dynamics, $\dot a=(u-a)/\tau$, with $\tau=30$~ms in the volumetric model (randomised between 10 and 40~ms during training). The MTU length $L(\mathbf q)$ is the mean fibre-path length as a function of the joint angles $\mathbf q$. With a rigid tendon of slack length $L_{ts}$, the muscle length is $L_m=L-L_{ts}$. With the constant-width pennation model \cite{de_groote_evaluation_2016}, the fibre length $l_f$, the pennation angle $\alpha$, and the fibre length and velocity normalised by the optimal fibre length $l_{\rm opt}$ and the maximum contraction velocity $v_{\max}$ are
\begin{gather}
  l_f=\sqrt{L_m^2+(l_{\rm opt}\sin\alpha_{\rm opt})^2},\qquad \cos\alpha=\frac{L_m}{l_f}, \nonumber\\
  \tilde l=\frac{l_f}{l_{\rm opt}},\qquad \tilde v=\frac{\dot l_f}{v_{\max}l_{\rm opt}},
  \label{eq:fibre}
\end{gather}
where $\alpha_{\rm opt}$ is the pennation angle at optimal fibre length. The force is
\begin{equation}
  F_T=F_{\max}\cos\alpha\,\big(a f_L(\tilde l) f_V(\tilde v)+f_{PE}(\tilde l)+\beta\tilde v\big),
  \label{eq:hill}
\end{equation}
clipped at zero, since a muscle can only pull, with $F_{\max}$ the maximum isometric force, $f_L$, $f_V$ and $f_{PE}$ the active force--length, force--velocity and passive force--length curves, and $\beta=0.1$ the fibre damping. The curves and $\beta$ follow De~Groote et al.\ \cite{de_groote_evaluation_2016}; $F_{\max}$ (scaled by 1.06 to the model's body mass), $l_{\rm opt}$, $\alpha_{\rm opt}$, $v_{\max}$ and $L_{ts}$ are those of the Rajagopal--Lai--Uhlrich model \cite{rajagopal_full_2016,lai_why_2017}. In the reduced model, $F_T$ acts along a line path on the bones (Sec.~\ref{sec:control}).

\paragraph{From force to tissue stress}
In the volumetric model, $F_T$ is distributed over the muscle's elements as an active stress along the fibres. Each muscle element $e$ carries the fibre stress $\sigma_e$, which enters its first Piola--Kirchhoff stress $\mathbf P_e$ along the current fibre direction $\mathbf F_e\mathbf d_e$, added to the passive Neo-Hookean response:
\begin{gather}
  \sigma_e=\frac{F_T\,\lVert\boldsymbol\phi_e\rVert}{Q}, \nonumber\\
  \mathbf P_e=\mathbf P_{\rm pass}(\mathbf F_e)+\sigma_e\,\frac{\mathbf F_e\mathbf d_e\otimes\mathbf d_e}{\lVert\mathbf F_e\mathbf d_e\rVert},
  \label{eq:stress}
\end{gather}
with $\mathbf F_e$ the element's deformation gradient. The stress is proportional to the local flux density, and because the flux through every cross-section is $Q$, it integrates to exactly $F_T$ over every cross-section of the muscle. The muscle force thus reaches the bones only through the tissue: activation commands force rather than length, and the shortening emerges from the balance between this stress, the load, the surrounding tissue and contact (Fig.~\ref{fig:modelling-workflow}d). Tendon elements carry no active stress; they are passive and elastic along their fibre direction.

\paragraph{Tissue material, sheets and contact}
All elements use the solver's stable Neo-Hookean energy \cite{chen_vertex_2024}. Muscle has the shear modulus of relaxed muscle, $\mu=8.6$\,kPa ($E=24.9$\,kPa, $\nu=0.45$), and a high bulk modulus, so volume is nearly but not strictly conserved. Tendon has a matrix of $E=2.8$\,MPa ($\mu\approx0.97$\,MPa), within the range of human ligament shear moduli \cite{weiss_ligament_2002}, and along its fibre direction a tension-only axial modulus of 456\,MPa, the secant modulus (36.5\,MPa at 8\,\% strain) of the human Achilles tendon in vivo \cite{magnusson_differential_2003}. Bones are rigid. The sheets are atlas shells bonded to one bone segment each. Retinacula, tendon sheaths and the plantar aponeurosis are stiff bands that touch only tendon tissue and hold and redirect tendons purely by contact (no via points); the crural fascia is a compliant sleeve. Tissue--tissue, tissue--sheet and tissue--bone contact act on the element boundary with Coulomb friction $\mu_c=0.1$; the feet meet a rigid floor with $\mu_c=0.8$.

\begin{figure}
    \centering
    \includegraphics[width=\linewidth]{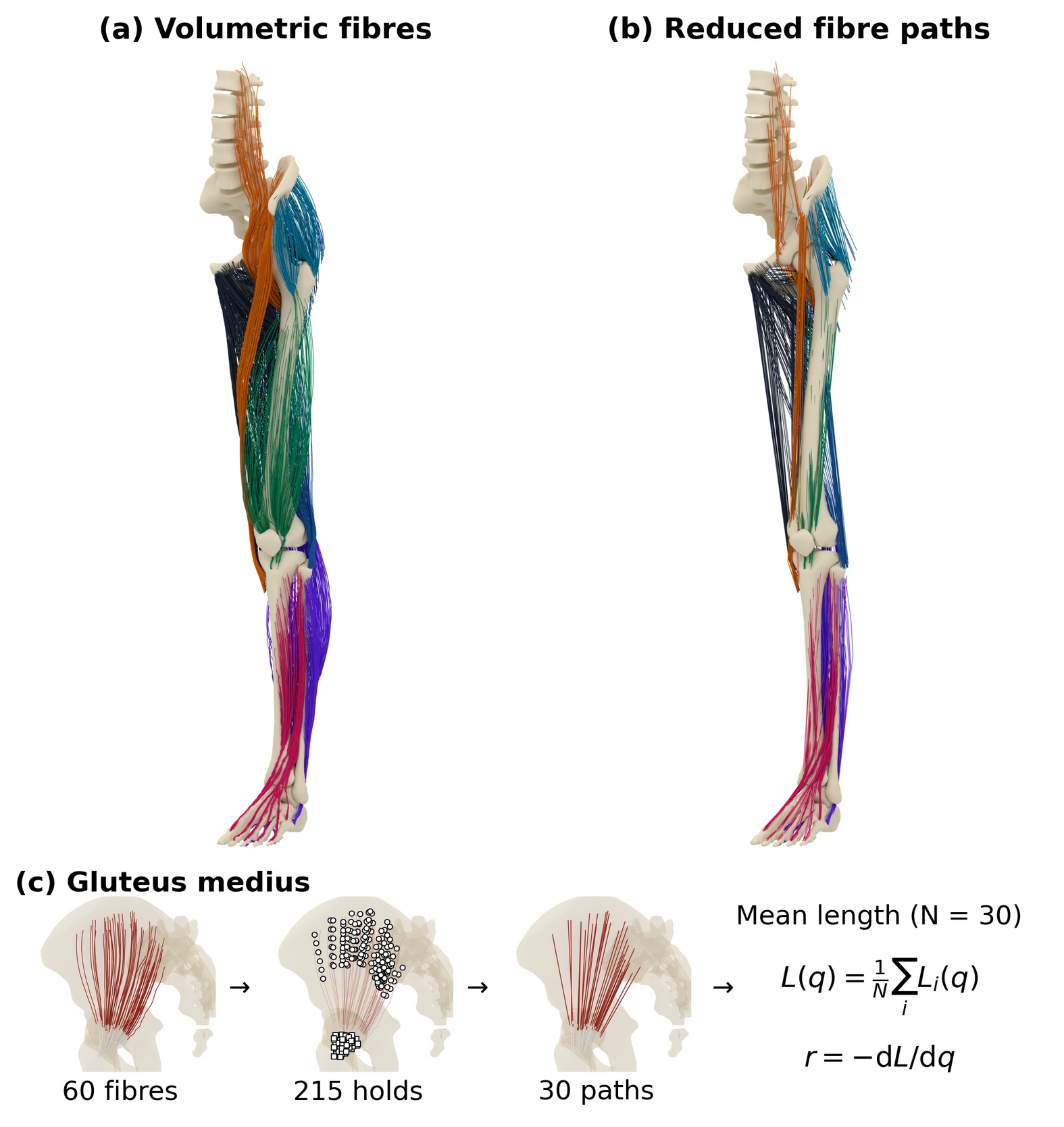}
    \caption{Fibre reduction. (a) 2,340 volumetric fibres (60 per muscle, left leg); (b) the 1,171 bone-held paths of the reduced model, 30 fibres per muscle (rectus femoris: one centreline path); (c) gluteus medius: 30 of its 60 fibres become paths; actuator length = their mean, moment arm $r=-\mathrm dL/\mathrm d\mathbf q$.}
    \label{fig:fiber_reduction}
\end{figure}

\begin{table}[t]
\caption{Tissue classes and their physical model.}
\label{tab:tissues}
\centering\footnotesize
\setlength{\tabcolsep}{2pt}
\begin{tabular}{@{}p{2.0cm}p{0.9cm}p{5.4cm}@{}}
\toprule
Tissue & Count & Physical model \\
\midrule
MTUs & 80 & FE (Neo-Hookean); one Hill law as fibre stress in the muscle elements; passive elastic tendon \\
Achilles tendon & 2 & FE, shared by the three triceps surae heads \\
Retinacula, sheaths & 20 & stiff shells on bone; redirect tendons by contact \\
Plantar aponeurosis & 2 & stiff shell on bone \\
Crural fascia & 2 & compliant shell around the shank \\
Bones & 7 & rigid segments (pelvis; thigh, shank, foot per leg); hinge/2-DoF joints \\
Upper body & 1 & rigid body, 2-DoF lumbar joint, two torque actuators \\
\midrule
\multicolumn{3}{@{}p{8.3cm}@{}}{\emph{Not simulated:} thigh fasciae and the iliotibial tract (its gluteus maximus part is bonded
to the femur), ligaments, cartilage, patellar motion, toe joints, skin and fat mechanics, trunk muscles.}\\
\bottomrule
\end{tabular}
\end{table}

\paragraph{Joints and mass}
Knees are hinges (axis through the femoral condylar centre), ankles have talocrural and subtalar axes, the hip joints have two degrees of freedom
(flexion--extension, ab-/adduction), and a 2-DoF lumbar joint carries the upper body, whose posture is held by two torque
actuators in place of the trunk muscles. Hip ab-/adduction has a passive spring (127\,N\,m/rad) for the unmodelled capsule and ligaments; the subtalar
joint has limits ($-15$ to $+25^\circ$) and damping. Segment masses are atlas volumes times densities (soft tissue 1060, bone 1700\,kg/m$^3$; the unsimulated fat and skin
inside the skin envelope at 950\,kg/m$^3$ as rigid passengers on the bones), 73.4\,kg in total.

\subsection{Control}\label{sec:control}
The model is driven in one of two modes (Fig.~\ref{fig:control-workflow}); in both, gravity, inertia, tissue elasticity, attachments and contact are active.

\paragraph{Kinematic} The bones are kinematic bodies whose poses follow the reference joint angles exactly, unaffected by any force. The muscles therefore deform with the prescribed motion and pull against it rather than moving it; all carry a constant tone ($a=0.10$) that keeps them taut.

\paragraph{Muscle-driven (kinetic)} The muscles move the body, activated by a policy trained with reinforcement learning. The volumetric model needs about 16\,min of wall time per simulated second, far too slow for the $\sim\!5\times10^8$ control steps of training, so the policy is trained on a reduced model of the same body: the same skeleton, masses and joints without soft tissue, one line actuator per MTU with the same Hill law (Fig.~\ref{fig:fiber_reduction}), and two torque actuators for the trunk. Per muscle group, the reduced model scales the actuator force by a gain and adds passive joint moments, both calibrated against the volumetric model (Table~\ref{tab:transfer_gap_groups}, ``Trained''). The actuator length $L(\mathbf q)$ is derived geometrically from the volumetric fibres: each fibre's rest path is posed with the bones it spans over the joint ranges, without simulating tissue deformation or contact, and $L$ is the mean of the fibre paths. Because every fibre carries an equal share of the flux, the moment of these paths under one Hill force, $F_T\sum_i w_i r_i(\mathbf q)$ with $w_i=1/N$, equals that of one actuator with moment arm $r=-\partial L/\partial\mathbf q$. The reduced model runs 17\,000 control steps per second in 4096 parallel environments on one GPU. The PPO policy imitates the reference motion under domain randomisation and is then applied unchanged to the volumetric body. There, the same $L(\mathbf q)$ sets each MTU's fibre state, and its force acts as fibre stress in the tissue (Eq.~\ref{eq:stress}): all muscle forces reach the skeleton through the deformable muscle and tendon tissue, which also changes shape, adds passive resistance and makes contact. The moment the tissue delivers can therefore differ from the reduced model's $F_T\,r$; Tables~\ref{tab:transfer_gap_groups} and~\ref{tab:transfer_gap_joints} quantify this transfer gap.

\subsection{Simulations}\label{sec:sim}
All volumetric runs use vertex block descent (VBD) \cite{chen_vertex_2024} in the Newton engine
\cite{noauthor_newton-physicsnewton_nodate} on one NVIDIA H100, at 2400 Hz for the kinematic walk and 9600 Hz for the muscle-driven walk, with 32 solver iterations per time step. The simulated task is level walking, with the mean gait of 138 adults from
Van Criekinge et al.\ \cite{van_criekinge_full-body_2023} at original tempo. Because the same joint trajectories can arise from different muscle recruitment patterns, the RL reward also contains an electromyography (EMG) term, as in RLMuscle \cite{li_rlmuscle_2026}: it pulls the activations of four muscle groups towards the cohort-mean EMG envelopes of Moreira et al.\ \cite{moreira_lower_2021}.

\subsection{Evaluation}
\paragraph{Size and runtime}
We report the computational demand as minutes of wall time per simulated second and GPU memory in GB.
\paragraph{Model health} We define model health as the integrity of the tissue discretisation during simulation and monitor it at every captured frame with three measures. The number of inverted tetrahedra counts elements turned inside out (negative volume, a node pushed through the opposite face), a local collapse that real tissue cannot undergo and that typically follows extreme compression or impact. The attachment gap is the distance between a node bonded to bone and its target in that bone's frame; bonds are stiff springs, so it is zero for a perfectly held attachment and grows as tissue pulls away. The element stretch ratio is the largest edge length relative to its rest length.
\paragraph{Functional movement simulations}
We evaluate level walking in three conditions: kinematic (volumetric), RL on the reduced model and RL on the volumetric model.
Results are 3D-rendered for qualitative, visual inspection using Blender; we report gait measures and joint-angle RMSE against the reference.
To quantify how soft tissue alters muscle force transmission, we compare, at the same state, the joint moment each muscle group commands (Hill force × the reduced model's path moment arm, as in a line-muscle model) with the moment its tissue actually delivers to the bones (delivery = gain delivered/commanded = force ratio × moment-arm ratio), per joint and gait phase.

\section{RESULTS}

\makeatletter
\begingroup
\renewenvironment{table}[1][]{%
  \par\medskip\def\@captype{table}%
}{\par}

\begin{figure}[!t]
  \centering
  \includegraphics[width=\linewidth]{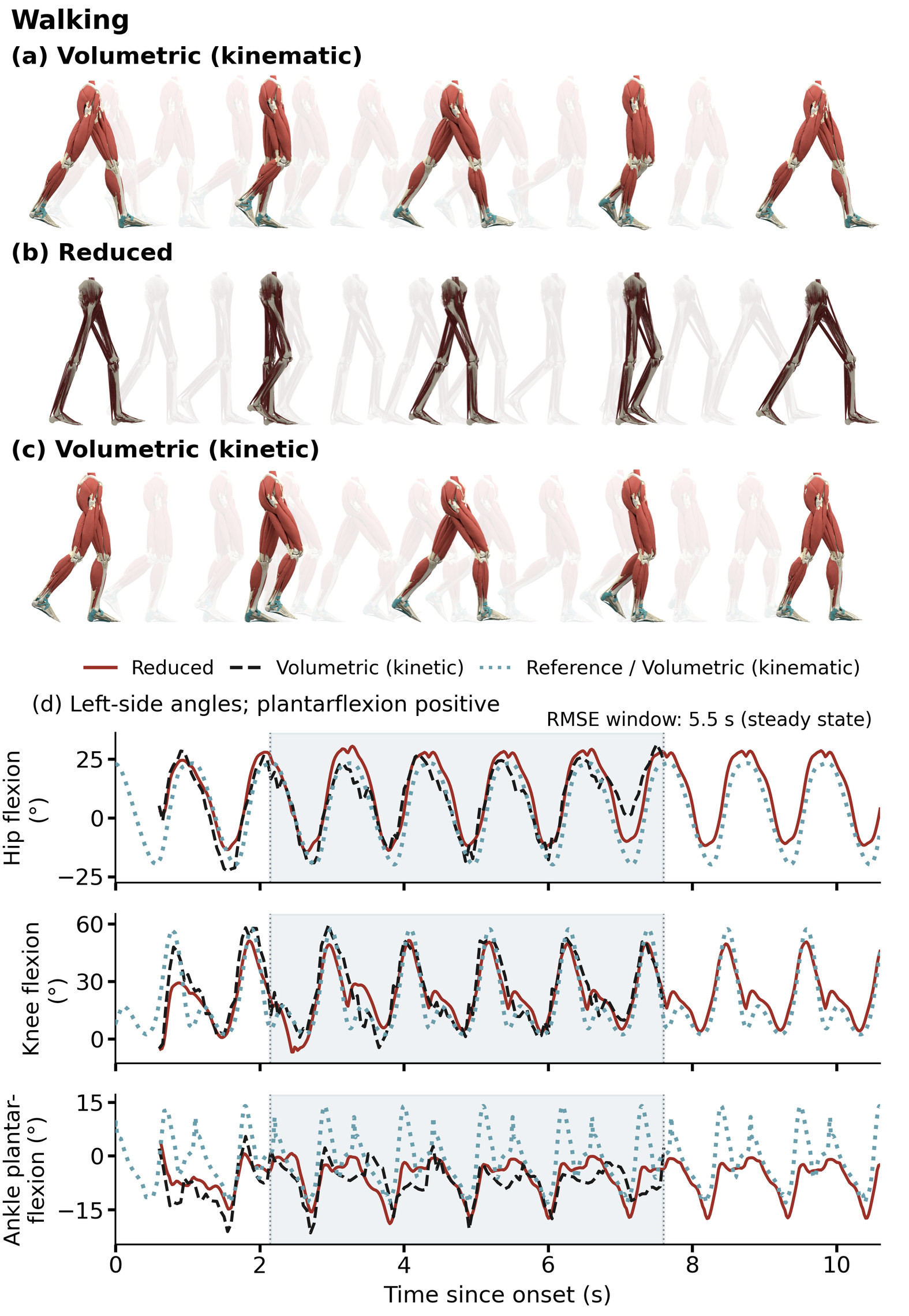}
  \caption{Walking. (a) Volumetric model, kinematic; (b) reduced model; (c) volumetric model, muscle-driven; (d) left-side joint angles, shaded: steady-state window used for the RMSE.}\label{fig:walk_renders}
    \ifdefined\tablebox\else\newsavebox{\tablebox}\fi
    \begin{table}[t]
    \centering
    \caption{Gait metrics (duration and steps from onset; other rows steady state from 1.54\,s).}
    \label{tab:tab_gait_walk}
    \scriptsize
    \setlength{\tabcolsep}{1.5pt}
    \begin{lrbox}{\tablebox}
    \begin{tabular*}{\columnwidth}{@{\extracolsep{\fill}}lccc@{}}
    \toprule
    Measure & Reference & Reduced & Volumetric\\
    \midrule
    Walking duration (s) & 10.0 & 10.0 & 7.0\\
    Total steps & 18 & 17 & 13\\
    Cadence (steps/min) & 109.1 & 109.8 & 111.1\\
    Cycle duration (s) & $1.10\,\pm\,0.00$ & $1.10\,\pm\,0.02$ & $1.10\,\pm\,0.18$\\
    Stance (\% cycle) & $53.6\,\pm\,2.3$ & $77.7\,\pm\,4.3$ & $64.9\,\pm\,7.0$\\
    Step length (m) & $0.62\,\pm\,0.00$ & $0.50\,\pm\,0.06$ & $0.40\,\pm\,0.14$\\
    Walking speed (m/s) & 1.12 & 0.91 & 0.71\\
    HS offset vs ref. (ms) & $0.0\,\pm\,0.0$ & $-70.5\,\pm\,16.5$ & $12.8\,\pm\,98.2$\\
    \bottomrule
    \end{tabular*}
    \end{lrbox}
    \typeout{TABLE-tab-gait-walk: \the\wd\tablebox}
    \ifdim\wd\tablebox>\columnwidth\errmessage{Table exceeds column}\fi
    \usebox{\tablebox}
    \par\smallskip
    \sbox{\tablebox}{\tiny Ref.: commanded gait, 10 s; HS: heel strike, foot advanced $>$0.15 m.}
    \typeout{NOTE-tab-gait-walk: \the\wd\tablebox}
    \ifdim\wd\tablebox>\columnwidth\errmessage{Footnote exceeds one line}\fi
    \usebox{\tablebox}
    \end{table}

    \ifdefined\tablebox\else\newsavebox{\tablebox}\fi
    \begin{table}[t]
    \centering
    \caption{Walk joint angles ($^\circ$): extrema and ROM.}
    \label{tab:tab_kinematics_walk}
    \scriptsize
    \setlength{\tabcolsep}{1pt}
    \begin{lrbox}{\tablebox}
    \begin{tabular*}{\columnwidth}{@{\extracolsep{\fill}}lcccccc@{}}
    \toprule
     & \multicolumn{2}{c}{Reference} & \multicolumn{2}{c}{Reduced} & \multicolumn{2}{c}{Volumetric}\\
    \cmidrule(lr){2-3}\cmidrule(lr){4-5}\cmidrule(l){6-7}
    Joint & min/max & ROM & min/max & ROM & min/max & ROM\\
    \midrule
    Hip flexion & $-$19.8/23.3 & 43.1 & $-$19.0/28.9 & 47.9 & $-$20.2/29.0 & 49.3\\
    Knee flexion & 2.3/57.2 & 54.9 & $-$7.0/52.1 & 59.1 & $-$4.8/56.2 & 60.9\\
    Ankle plantarfl. & $-$13.1/13.9 & 27.0 & $-$16.7/1.5 & 18.1 & $-$19.3/4.3 & 23.5\\
    \bottomrule
    \end{tabular*}
    \end{lrbox}
    \typeout{TABLE-tab-kinematics-walk: \the\wd\tablebox}
    \ifdim\wd\tablebox>\columnwidth\errmessage{Table exceeds column}\fi
    \usebox{\tablebox}
    \par\smallskip
    \sbox{\tablebox}{\tiny Walk: per-side, averaged; RMSE in Table~\ref{tab:tab_rmse_final_v4}.}
    \typeout{NOTE-tab-kinematics-walk: \the\wd\tablebox}
    \ifdim\wd\tablebox>\columnwidth\errmessage{Footnote exceeds one line}\fi
    \usebox{\tablebox}
    \end{table}
\end{figure}

\endgroup
\makeatother

\paragraph{Size and runtime}
The volumetric model has 290,652 tetrahedra (109,550 nodes) in 80 MTUs, 2 Achilles tendons and 24 sheets, 8 rigid bodies and 18 DoF, driven by 82 actuators (80 MTUs and 2 trunk torques). The kinematic walk took 4.6 min of wall time per simulated second on one H100 and about 5 GB of GPU memory. The walking policy was trained on the reduced model in about 8 h on one GPU (4096 parallel environments), in a sequence of fine-tuning stages across model revisions. Running the volumetric model under RL control took 15.9 min per simulated second at the 9600\,Hz solver rate (9.0 min at 4800\,Hz), with similar memory.

\ifdefined\tablebox\else\newsavebox{\tablebox}\fi
\begin{table}[t]
\centering
\caption{Joint-angle RMSE}
\label{tab:tab_rmse_final_v4}
\scriptsize
\setlength{\tabcolsep}{1.5pt}
\begin{lrbox}{\tablebox}
\begin{tabular*}{\columnwidth}{@{\extracolsep{\fill}}lcccccc@{}}
\toprule
Model & \shortstack{Hip\\$^\circ$} & \% ROM & \shortstack{Knee\\$^\circ$} & \% ROM & \shortstack{Ankle\\$^\circ$} & \% ROM\\
\midrule
Red. & 5.63 & 13.07 & 7.33 & 13.36 & 6.74 & 24.98\\
Vol. & 8.53 & 19.81 & 8.60 & 15.66 & 8.96 & 33.23\\
Vol.\ vs Red. & 8.27 & 17.03 & 7.67 & 12.98 & 4.19 & 23.07\\
\bottomrule
\end{tabular*}
\end{lrbox}
\typeout{TABLE-tab-rmse-final-v4: \the\wd\tablebox}
\ifdim\wd\tablebox>\columnwidth\errmessage{Table exceeds column}\fi
\usebox{\tablebox}
\par\smallskip
\sbox{\tablebox}{\tiny Walk: steady state 1.54--7.0 s, sides pooled; raw clocks.}
\typeout{NOTE-tab-rmse-final-v4: \the\wd\tablebox}
\ifdim\wd\tablebox>\columnwidth\errmessage{Footnote exceeds one line}\fi
\usebox{\tablebox}
\end{table}

\paragraph{Model health}
In the kinematic walk (10\,s, 9 gait cycles), at most 3 elements of any muscle inverted (7 summed over all bodies), all attachment gaps stayed below 1.4\,mm and the largest element stretch was 3.7$\times$, in the fibularis brevis. Under RL control, at most 6 elements of any muscle inverted, muscle attachment gaps stayed below 1.7\,mm (tendon sheaths and Achilles tendon up to 6.9\,mm) and the largest stretch was 4.3$\times$, in the iliacus.

\ifdefined\tablebox\else\newsavebox{\tablebox}\fi
\begin{table}[t]
\centering
\caption{Transfer gap per muscle group: commanded vs.\ delivered moment.}
\label{tab:transfer_gap_groups}
\scriptsize
\setlength{\tabcolsep}{1.5pt}
\begin{lrbox}{\tablebox}
\begin{tabular*}{\columnwidth}{@{\extracolsep{\fill}}llrrrrrrr@{}}
\toprule
 & & \multicolumn{2}{c}{rms (N\,m)} & \multicolumn{2}{c}{Delivery} & & & \\
\cmidrule(lr){3-4}\cmidrule(lr){5-6}
Group & Joint & cmd & del & stance & swing & Force & Arm & Trained\\
\midrule
Gluteus max. & hip fl. & 11 & 13 & 1.14 & \textbf{1.32} & 0.90 & \textbf{1.32} & 1.12\\
Hamstrings & hip fl. & 31 & 29 & 1.11 & 0.77 & 0.89 & 0.99 & 0.30\\
Hamstrings & knee & 15 & 14 & 1.13 & 0.89 & 0.89 & 1.05 & 0.30\\
Hip flexors & hip fl. & 41 & 34 & 0.88 & 0.80 & 0.89 & 0.93 & 0.84\\
Rectus fem. & hip fl. & 6 & 31 & \textbf{5.03} & \textbf{3.34} & 0.99 & \textbf{4.79} & 1.11\\
Rectus fem. & knee & 13 & 14 & 1.12 & 1.30 & 0.99 & 1.14 & 1.11\\
Vasti & knee & 18 & 21 & 1.10 & 1.24 & 0.88 & 1.28 & 0.75\\
Biceps fem. s.h. & knee & 6 & 1 & \textbf{0.19} & \textbf{0.17} & \textbf{0.32} & \textbf{0.54} & 0.50\\
Triceps surae$^*$ & knee & 13 & 50 & \textbf{3.80} & \textbf{3.15} & \textbf{0.60} & \textbf{6.21} & 0.78\\
Triceps surae & ankle & 48 & 39 & 0.81 & 0.82 & 0.86 & 0.95 & 0.78\\
Deep plantarfl. & ankle & 5 & 2 & \textbf{0.30} & \textbf{0.40} & \textbf{0.15} & \textbf{2.13} & 0.78\\
Fibularis & ankle & 3 & 2 & 0.70 & 0.88 & \textbf{0.56} & \textbf{1.32} & 0.35\\
Tib.\,ant.\,+\,EHL & ankle & 16 & 18 & 1.08 & 1.24 & 0.95 & 1.18 & 1.04\\
Toe extensors & ankle & 4 & 3 & 0.81 & 0.81 & \textbf{0.55} & \textbf{1.51} & 0.97\\
Hip abductors & hip ad. & 64 & 65 & 1.01 & 1.04 & 0.94 & 1.08 & 1.00\\
Adductors & hip ad. & 38 & 37 & 0.97 & 0.97 & 0.98 & 0.99 & 0.59\\
Adductor magnus & hip fl. & 15 & 4 & \textbf{0.22} & 1.08 & 1.00 & \textbf{0.26} & 1.00\\
\bottomrule
\end{tabular*}
\end{lrbox}
\typeout{TABLE-transfer-groups: \the\wd\tablebox}
\ifdim\wd\tablebox>\columnwidth\errmessage{Table exceeds column}\fi
\usebox{\tablebox}
\par\smallskip
\parbox{\columnwidth}{\tiny cmd: Hill force $\times$ reduced-model path arm; del: tissue wrench on the bones; delivery = least-squares gain del/cmd = force ratio $\times$ arm ratio; trained: reduced-model group gain; bold: outside 0.7--1.3. $^*$Includes contact of the triceps surae on the tibia.}
\end{table}

\begin{table}[t]
\centering
\caption{Transfer gap per joint: all tissues vs.\ summed commanded moment.}
\label{tab:transfer_gap_joints}
\scriptsize
\setlength{\tabcolsep}{1.5pt}
\begin{lrbox}{\tablebox}
\begin{tabular*}{\columnwidth}{@{\extracolsep{\fill}}llrrrrrrrr@{}}
\toprule
 & & & & & & & \multicolumn{2}{c}{Reduced} & \\
\cmidrule(lr){8-9}
Joint & Phase & cmd & tissue & del. & $r$ & non-Hill & passive & total & ID\\
\midrule
Hip fl. & stance & $+17$ & $+26$ & 1.03 & 0.68 & $+9$ & $+2$ & $+19$ & $+48$\\
Hip fl. & swing & $+18$ & $+4$ & \textbf{0.51} & 0.91 & $-14$ & $-16$ & $+8$ & $+4$\\
Knee & stance & $-12$ & $-24$ & 1.16 & 0.62 & $-12$ & $-5$ & $-21$ & $-38$\\
Knee & swing & $+20$ & $-2$ & \textbf{0.17} & 0.73 & $-22$ & $-12$ & $-8$ & $+2$\\
Ankle & stance & $-29$ & $-16$ & 0.79 & 1.00 & $+13$ & $-1$ & $-21$ & $-14$\\
Ankle & swing & $-9$ & $+0$ & \textbf{0.05} & 0.68 & $+9$ & $-0$ & $-4$ & $+0$\\
\bottomrule
\end{tabular*}
\end{lrbox}
\typeout{TABLE-transfer-joints: \the\wd\tablebox}
\ifdim\wd\tablebox>\columnwidth\errmessage{Table exceeds column}\fi
\usebox{\tablebox}
\par\smallskip
\parbox{\columnwidth}{\tiny Mean moments (N\,m; $+$ flexion/dorsiflexion). del.: gain tissue/cmd ($r$: correlation); non-Hill: tissue $-$ cmd; ID: inverse dynamics of the volumetric motion; bold: outside 0.7--1.3.}
\end{table}

\paragraph{Functional movement simulations}
The kinematic walk, which has no joint-angle error by construction, stayed healthy (see Model Health), and its muscles remained taut throughout under the constant tone. The reduced RL model walked for the full 10\,s episode without falling, taking 17 steps over 8.5\,m. Deployed unchanged on the volumetric model, the same policy walked 4.87\,m in 7\,s (13 steps, 111 steps/min, 0.71\,m/s) and was still upright and walking when the simulation ended (limited to 7\,s of walking for computational reasons). It tracked the reference cycle by cycle (Fig.~\ref{fig:walk_renders}) with steady-state RMSE of 8.5, 8.6 and 9.0$^\circ$ at hip, knee and ankle, against the reduced model's 5.6, 7.3 and 6.7$^\circ$ (Table~\ref{tab:tab_rmse_final_v4}). The volumetric body swings hip and knee through a larger range than the reduced model and the reference (ROM 49 and 61$^\circ$ against 43 and 55$^\circ$; Table~\ref{tab:tab_kinematics_walk}) and walks with shorter steps and a longer stance (0.40\,m and 65\,\% of the cycle, against 0.62\,m and 54\,\%; Table~\ref{tab:tab_gait_walk}). The ankle is tracked worst, both against the reference (33\,\% of its ROM, against 16--20\,\% at hip and knee) and between the two models (23\,\%, against 17 and 13\,\%). Part of this error is already present in the reduced model (25\,\%), whose ankle under-uses plantarflexion (peak 1.5$^\circ$ against 13.9$^\circ$); the transfer to the volumetric body adds to it.

\paragraph{Soft-tissue effects on force transmission}
Tables~\ref{tab:transfer_gap_groups} and~\ref{tab:transfer_gap_joints} compare, at the same state, the moment each muscle group commands with the moment its tissue delivers to the bones. In stance, the prime movers deliver close to what they command (0.8--1.15: gluteus maximus, hamstrings, hip flexors, vasti, triceps surae at the ankle, tibialis anterior, ab- and adductors). Per joint, however, the tissue adds moments that no Hill law commands, largest in swing: the knee receives only 0.17 of the commanded flexion moment (non-Hill moment $-22$\,N\,m, against $-12$\,N\,m of passive moment in the reduced model), the hip 0.51 and the ankle 0.05. In stance these moments are smaller at hip and knee ($+9$, $-12$\,N\,m) but larger at the ankle ($+13$\,N\,m). Individual groups depart in two directions. Some deliver more at an unchanged force: rectus femoris 5.0 times its commanded hip-flexion moment (force ratio 0.99, arm ratio 4.8), and the triceps surae 3.8 times its commanded knee moment through contact on the tibia (arm ratio 6.2); per-group values include contact with neighbouring muscles, so the joint totals are the more reliable measure. Small, thin muscles instead lose force in the tissue: the short head of biceps femoris delivers 0.17--0.19 of its knee moment (force ratio 0.32), the deep plantarflexors 0.30--0.40 (force ratio 0.15). These departures may be physiological soft-tissue effects (wrapping, contact, shared force), artefacts of the volumetric construction (too-stiff tissue, attachment geometry, coarse meshes of thin muscles) or simplifications of the reduced model (path moment arms, lumped passive moments); their magnitude, above human passive joint moments, indicates that construction artefacts contribute (Sec.~\ref{sec:solver}).

\section{DISCUSSION}
\subsection{Concept and Feasibility}
This work proposes an anatomy-first route to human digital twins, in which an anatomical atlas is turned step by step into a physics simulation. The muscles are the natural first layer, since they move the body. To serve as a functional layer they must be volumetric, so that force transmission and tissue deformation are coupled, and they must remain controllable at a practical computational cost. Our lower-limb model meets both requirements: muscle forces reach the skeleton through deforming, contacting soft tissue; a walking policy learned on a reduced model of the same body drives the volumetric model without retraining; and simulation takes 4.6--15.9\,min per simulated second on a single GPU.

\subsection{Transfer gap and solver resolution}\label{sec:solver}
In the muscle-driven volumetric model, most muscle groups deliver close to the moment the same Hill force produces in the reduced model (0.8--1.15 for the prime movers in stance). Where groups depart, the cause is mostly geometric: the tissue path and contact change the effective moment arm, so that rectus femoris delivers 5.0 times its commanded hip moment at an unchanged force, while only thin muscles also lose force in the tissue (short head of biceps femoris and deep plantarflexors, force ratios 0.32 and 0.15). In addition, the tissue adds phase-dependent joint moments that no Hill law commands, largest at the knee in swing ($-22$\,N\,m, against $-12$\,N\,m of passive moment in the reduced model). Their mechanisms, contact and wrapping over bone and force shared between muscles, exist in vivo and are absent from line-muscle models, but their magnitude is five to seven times the human passive knee moment over the swing range (about $-3$ to $-4$\,N\,m \cite{riener_identification_1999}), which points to too-stiff tissue and other construction artefacts. Part of these moments depends on muscle activation. Rather than tuning the reduced model by hand, these effects are a calibration target: measuring moment arms, passive joint moments and their activation dependence directly in the volumetric model would let the reduced model learn the body it runs on.

The volumetric simulation is also sensitive to its time step. At 4800\,Hz the same policy walked in one of three runs (RMSE 12.4, 10.3 and 9.7$^\circ$ in the run that walked); both failures were numerical breakdowns at heel strike. At 9600\,Hz all runs walked, at 1.8 times the compute.

\subsection{Related work}
Movement control with musculoskeletal models relies on compact muscle--tendon actuators, as in OpenSim gait models and the MuJoCo-based MyoSuite, which make repeated simulation practical \cite{rajagopal_full_2016,caggiano_myosuite_2022}. KINESIS and KinTwin learn controllers on such reduced models that reproduce observed movement \cite{simos_kinesis_2026,cotton_kintwin_2025}; KinTwin additionally individualises the model's anthropometric parameters per participant, a direction our framework could follow by fitting the anatomy itself to individual subjects.

Volumetric muscle models have mostly been studied without such control. Blemker and Delp used prescribed skeletal motion to study deformation and fibre-level moment arms of hip muscles \cite{blemker_three-dimensional_2005}, Fan et al.\ simulated active volumetric muscles but left control out of scope \cite{fan_active_2014}, and Feng et al.\ used active volumetric contraction for hip abduction and knee lifting \cite{feng_development_2025}. Lee et al.\ controlled volumetric upper-body muscles \cite{lee_dexterous_2018}, but quasi-statically, with wire tendons, without tissue contact, and with each task's motion optimised rather than imitated from observation.

Closest to our approach, RLMuscle trains an EMG-informed policy in a reduced model and transfers the resulting skeletal motion and activations to a volumetric animation character \cite{li_rlmuscle_2026}. In our muscle-driven mode, by contrast, the policy's activations drive the forward volumetric simulation itself: the skeletal motion results from muscle forces transmitted through deformable muscle and tendon tissue, rather than volumetric deformation being computed from a reduced skeletal rollout.

\subsection{Limitations and Outlook}
The goal of this work was a first end-to-end implementation of the anatomy-to-simulation approach; each of its stages can be refined.

Training currently requires the reduced model because volumetric simulation is slow. Faster solvers, such as the extended position-based dynamics used by RLMuscle \cite{li_rlmuscle_2026}, could allow training or fine-tuning directly on the volumetric body, provided they preserve the forces transmitted through the tissue; until then, the reduced model should be calibrated against the volumetric one (Sec.~\ref{sec:solver}). The model itself remains incomplete: pennation enters only through the lumped Hill law rather than through pennate fibre fields, joint degrees of freedom are set around defined joint axes rather than emerging from cartilage, menisci and ligaments \cite{chokhandre_open_2023}, fat tissue is absent from the atlas, and the trunk and upper limbs are not yet modelled.

The anatomy is a generic male atlas. Registering Z-Anatomy to subject-specific CT or MRI segmentations \cite{mckay_musclemap_2024,wasserthal_totalsegmentator_2023,akinci_dantonoli_totalsegmentator_2025,scheys_atlas-based_2009}, or predicting the tissue distribution from the body surface where no scans exist \cite{keller_hit_2024,alvarado_soma_2026}, would personalise it, with muscle strength and tissue properties calibrated separately. Surface observations, from 4D scans \cite{parrilla_move_2019} or 4D Gaussian splatting \cite{jiang_hifi4g_2023} that capture soft-tissue dynamics to video-based estimators \cite{yang_sam_nodate,velasquez_mamma_2026}, could then be coupled with the simulated body in a shared optimisation where observation and model constrain and inform each other end-to-end. Validation so far uses gait kinematics \cite{van_criekinge_full-body_2023} and normative EMG as a training prior \cite{moreira_lower_2021}; dual fluoroscopy, ultrasound and EMG could test bone motion, muscle deformation and recruitment \cite{van_de_velde_application_2010,fukunaga_vivo_2001} to validate and further refine the model.

Much remains before the broader vision is realised. Yet every stage, from atlas to volumetric muscle model to controlled movement, has proven feasible with open tools and largely automated steps. This makes the anatomy-first pipeline a candidate shared framework in which human digital twins can be built, studied and compared across domains, and onto which further physiological models can be added on a common anatomical foundation.

\section*{ACKNOWLEDGMENT}
AI-assisted coding and research agents, including Claude (Anthropic) and Codex (OpenAI), were used for coding, running experiments, and assistance with manuscript preparation. The manuscript was extensively reviewed and verified by the authors, who take full responsibility for its
content.


\makeatletter
\let\origthebibliography\thebibliography
\renewcommand{\thebibliography}[1]{\origthebibliography{#1}\scriptsize\setlength{\itemsep}{2pt}}
\makeatother

\bibliographystyle{IEEEtran}
\bibliography{references,ieeecontrol}

@IEEEtranBSTCTL{IEEEexample:BSTcontrol,
  CTLuse_forced_etal = "yes",
  CTLmax_names_forced_etal = "6",
  CTLnames_show_etal = "1"}

@misc{jiang_hifi4g_2023,
	title = {{HiFi4G}: {High}-{Fidelity} {Human} {Performance} {Rendering} via {Compact} {Gaussian} {Splatting}},
	shorttitle = {{HiFi4G}},
	url = {http://arxiv.org/abs/2312.03461},
	doi = {10.48550/arXiv.2312.03461},
	language = {en},
	urldate = {2026-11-21},
	publisher = {arXiv},
	author = {Jiang, Yuheng and Shen, Zhehao and Wang, Penghao and Su, Zhuo and Hong, Yu and Zhang, Yingliang and Yu, Jingyi and Xu, Lan},
	month = dec,
	year = {2023},
	note = {arXiv:2312.03461 [cs.CV]},
}

@article{riener_identification_1999,
	title = {Identification of passive elastic joint moments in the lower extremities},
	volume = {32},
	issn = {0021-9290},
	url = {https://www.sciencedirect.com/science/article/pii/S0021929099000093},
	doi = {10.1016/S0021-9290(99)00009-3},
	number = {5},
	urldate = {2026-11-20},
	journal = {Journal of Biomechanics},
	author = {Riener, Robert and Edrich, Thomas},
	month = may,
	year = {1999},
	pages = {539--544},
}

@article{weiss_ligament_2002,
	title = {Ligament material behavior is nonlinear, viscoelastic and rate-independent under shear loading},
	volume = {35},
	issn = {0021-9290},
	url = {https://www.sciencedirect.com/science/article/pii/S0021929002000416},
	doi = {10.1016/S0021-9290(02)00041-6},
	number = {7},
	urldate = {2026-11-20},
	journal = {Journal of Biomechanics},
	author = {Weiss, Jeffrey A and Gardiner, John C and Bonifasi-Lista, Carlos},
	month = jul,
	year = {2002},
	pages = {943--950},
}

@article{magnusson_differential_2003,
	title = {Differential strain patterns of the human gastrocnemius aponeurosis and free tendon, in vivo},
	volume = {177},
	issn = {0001-6772},
	doi = {10.1046/j.1365-201X.2003.01048.x},
	language = {eng},
	number = {2},
	journal = {Acta Physiologica Scandinavica},
	author = {Magnusson, S. P. and Hansen, P. and Aagaard, P. and Brønd, J. and Dyhre-Poulsen, P. and Bojsen-Moller, J. and Kjaer, M.},
	month = feb,
	year = {2003},
	pages = {185--195},
}

@article{moreira_lower_2021,
	title = {Lower limb kinematic, kinetic, and {EMG} data from young healthy humans during walking at controlled speeds},
	volume = {8},
	issn = {2052-4463},
	doi = {10.1038/s41597-021-00881-3},
	language = {eng},
	number = {1},
	journal = {Scientific Data},
	author = {Moreira, Luís and Figueiredo, Joana and Fonseca, Pedro and Vilas-Boas, João P. and Santos, Cristina P.},
	month = apr,
	year = {2021},
	pages = {103},
}

@article{huijing_epimuscular_2009,
	title = {Epimuscular myofascial force transmission: {A} historical review and implications for new research. {International} society of biomechanics {Muybridge} award lecture, {Taipei}, 2007},
	volume = {42},
	issn = {0021-9290},
	shorttitle = {Epimuscular myofascial force transmission},
	url = {https://www.sciencedirect.com/science/article/pii/S0021929008004818},
	doi = {10.1016/j.jbiomech.2008.09.027},
	number = {1},
	urldate = {2026-11-16},
	journal = {Journal of Biomechanics},
	author = {Huijing, Peter A.},
	month = jan,
	year = {2009},
	pages = {9--21},
}

@article{lee_dexterous_2018,
	title = {Dexterous manipulation and control with volumetric muscles},
	volume = {37},
	issn = {0730-0301},
	url = {https://dl.acm.org/doi/10.1145/3197517.3201330},
	doi = {10.1145/3197517.3201330},
	number = {4},
	urldate = {2026-11-16},
	journal = {ACM Transactions on Graphics (TOG)},
	author = {Lee, Seunghwan and Yu, Ri and Park, Jungnam and Aanjaneya, Mridul and Sifakis, Eftychios and Lee, Jehee},
	month = jul,
	year = {2018},
	pages = {57:1--57:13},
}

@article{fan_active_2014,
	title = {Active volumetric musculoskeletal systems},
	volume = {33},
	issn = {0730-0301},
	url = {https://dl.acm.org/doi/10.1145/2601097.2601215},
	doi = {10.1145/2601097.2601215},
	number = {4},
	urldate = {2026-11-16},
	journal = {ACM Transactions on Graphics (TOG)},
	author = {Fan, Ye and Litven, Joshua and Pai, Dinesh K.},
	month = jul,
	year = {2014},
	pages = {152:1--152:9},
}

@misc{schulman_proximal_2017,
	title = {Proximal {Policy} {Optimization} {Algorithms}},
	url = {http://arxiv.org/abs/1707.06347},
	doi = {10.48550/arXiv.1707.06347},
	urldate = {2026-11-15},
	publisher = {arXiv},
	author = {Schulman, John and Wolski, Filip and Dhariwal, Prafulla and Radford, Alec and Klimov, Oleg},
	month = aug,
	year = {2017},
	note = {arXiv:1707.06347 [cs.LG]},
}

@article{chokhandre_open_2023,
	title = {Open {Knee}(s): {A} {Free} and {Open} {Source} {Library} of {Specimen}-{Specific} {Models} and {Related} {Digital} {Assets} for {Finite} {Element} {Analysis} of the {Knee} {Joint}},
	volume = {51},
	issn = {0090-6964},
	shorttitle = {Open {Knee}(s)},
	url = {https://pmc.ncbi.nlm.nih.gov/articles/PMC9832097/},
	doi = {10.1007/s10439-022-03074-0},
	number = {1},
	urldate = {2026-11-11},
	journal = {Annals of Biomedical Engineering},
	author = {Chokhandre, Snehal and Schwartz, Ariel and Klonowski, Ellen and Landis, Benjamin and Erdemir, Ahmet},
	year = {2023},
	pmid = {36104640},
	pmcid = {PMC9832097},
	pages = {10--23},
}

@article{fukunaga_vivo_2001,
	title = {In vivo behaviour of human muscle tendon during walking},
	volume = {268},
	issn = {0962-8452},
	doi = {10.1098/rspb.2000.1361},
	language = {eng},
	number = {1464},
	journal = {Proceedings. Biological Sciences},
	author = {Fukunaga, T. and Kubo, K. and Kawakami, Y. and Fukashiro, S. and Kanehisa, H. and Maganaris, C. N.},
	month = feb,
	year = {2001},
	pmcid = {PMC1088596},
	pmid = {11217891},
	pages = {229--233},
}

@article{van_de_velde_application_2010,
	title = {Application guidelines for dynamic knee joint analysis with a dual fluoroscopic imaging system},
	volume = {76},
	issn = {0001-6462},
	language = {eng},
	number = {1},
	journal = {Acta Orthopaedica Belgica},
	author = {Van de Velde, Samuel K. and Hosseini, Ali and Kozánek, Michal and Gill, Thomas J. and Rubash, Harry E. and Li, Guoan},
	month = feb,
	year = {2010},
	pmid = {20306974},
	pages = {107--113},
}

@inproceedings{todorov_mujoco_2012,
	title = {{MuJoCo}: {A} physics engine for model-based control},
	shorttitle = {{MuJoCo}},
	url = {https://ieeexplore.ieee.org/document/6386109},
	doi = {10.1109/IROS.2012.6386109},
	urldate = {2026-11-09},
	booktitle = {2012 {IEEE}/{RSJ} {International} {Conference} on {Intelligent} {Robots} and {Systems}},
	author = {Todorov, Emanuel and Erez, Tom and Tassa, Yuval},
	month = oct,
	year = {2012},
	note = {ISSN: 2153-0866},
	pages = {5026--5033},
}

@article{akinci_dantonoli_totalsegmentator_2025,
	title = {{TotalSegmentator} {MRI}: {Robust} {Sequence}-independent {Segmentation} of {Multiple} {Anatomic} {Structures} in {MRI}},
	volume = {314},
	issn = {0033-8419, 1527-1315},
	shorttitle = {{TotalSegmentator} {MRI}},
	url = {http://pubs.rsna.org/doi/10.1148/radiol.241613},
	doi = {10.1148/radiol.241613},
	language = {en},
	number = {2},
	urldate = {2026-11-06},
	journal = {Radiology},
	author = {Akinci D’Antonoli, Tugba and Berger, Lucas K. and Indrakanti, Ashraya K. and Vishwanathan, Nathan and Weiss, Jakob and Jung, Matthias and Berkarda, Zeynep and Rau, Alexander and Reisert, Marco and Küstner, Thomas and Walter, Alexandra and Merkle, Elmar M. and Boll, Daniel T. and Breit, Hanns-Christian and Nicoli, Andrew Phillip and Segeroth, Martin and Cyriac, Joshy and Yang, Shan and Wasserthal, Jakob},
	month = feb,
	year = {2025},
	pages = {e241613},
}

@article{wasserthal_totalsegmentator_2023,
	title = {{TotalSegmentator}: {Robust} {Segmentation} of 104 {Anatomic} {Structures} in {CT} {Images}},
	volume = {5},
	shorttitle = {{TotalSegmentator}},
	url = {https://pubs.rsna.org/doi/10.1148/ryai.230024},
	doi = {10.1148/ryai.230024},
	number = {5},
	urldate = {2026-11-06},
	journal = {Radiology: Artificial Intelligence},
	author = {Wasserthal, Jakob and Breit, Hanns-Christian and Meyer, Manfred T. and Pradella, Maurice and Hinck, Daniel and Sauter, Alexander W. and Heye, Tobias and Boll, Daniel T. and Cyriac, Joshy and Yang, Shan and Bach, Michael and Segeroth, Martin},
	month = sep,
	year = {2023},
	note = {Publisher: Radiological Society of North America},
	pages = {e230024},
}

@article{scheys_atlas-based_2009,
	title = {Atlas-based non-rigid image registration to automatically define line-of-action muscle models: {A} validation study},
	volume = {42},
	issn = {0021-9290},
	shorttitle = {Atlas-based non-rigid image registration to automatically define line-of-action muscle models},
	url = {https://www.sciencedirect.com/science/article/pii/S0021929008006660},
	doi = {10.1016/j.jbiomech.2008.12.014},
	number = {5},
	urldate = {2026-11-06},
	journal = {Journal of Biomechanics},
	author = {Scheys, Lennart and Loeckx, Dirk and Spaepen, Arthur and Suetens, Paul and Jonkers, Ilse},
	month = mar,
	year = {2009},
	pages = {565--572},
}

@article{mckay_musclemap_2024,
	title = {{MuscleMap}: {An} {Open}-{Source}, {Community}-{Supported} {Consortium} for {Whole}-{Body} {Quantitative} {MRI} of {Muscle}},
	volume = {10},
	issn = {2313-433X},
	shorttitle = {{MuscleMap}},
	url = {https://pmc.ncbi.nlm.nih.gov/articles/PMC11595196/},
	doi = {10.3390/jimaging10110262},
	number = {11},
	urldate = {2026-11-06},
	journal = {Journal of Imaging},
	author = {McKay, Marnee J. and Weber, Kenneth A. and Wesselink, Evert O. and Smith, Zachary A. and Abbott, Rebecca and Anderson, David B. and Ashton-James, Claire E. and Atyeo, John and Beach, Aaron J. and Burns, Joshua and Clarke, Stephen and Collins, Natalie J. and Coppieters, Michel W. and Cornwall, Jon and Crawford, Rebecca J. and De Martino, Enrico and Dunn, Adam G. and Eyles, Jillian P. and Feng, Henry J. and Fortin, Maryse and Franettovich Smith, Melinda M. and Galloway, Graham and Gandomkar, Ziba and Glastras, Sarah and Henderson, Luke A. and Hides, Julie A. and Hiller, Claire E. and Hilmer, Sarah N. and Hoggarth, Mark A. and Kim, Brian and Lal, Navneet and LaPorta, Laura and Magnussen, John S. and Maloney, Sarah and March, Lyn and Nackley, Andrea G. and O’Leary, Shaun P. and Peolsson, Anneli and Perraton, Zuzana and Pool-Goudzwaard, Annelies L. and Schnitzler, Margaret and Seitz, Amee L. and Semciw, Adam I. and Sheard, Philip W. and Smith, Andrew C. and Snodgrass, Suzanne J. and Sullivan, Justin and Tran, Vienna and Valentin, Stephanie and Walton, David M. and Wishart, Laurelie R. and Elliott, James M.},
	month = oct,
	year = {2024},
	pmid = {39590726},
	pmcid = {PMC11595196},
	pages = {262},
}

@inproceedings{parrilla_move_2019,
	title = {{MOVE} {4D}: {Accurate} {High}-{Speed} {3D} {Body} {Models} in {Motion}},
	isbn = {978-3-033-07528-3},
	shorttitle = {{MOVE} {4D}},
	url = {https://proc.3dbody.tech/abstracts/2019/19030parrilla-eabs.html},
	doi = {10.15221/19.030},
	urldate = {2026-11-06},
	author = {Parrilla, Eduardo and Ballester, Alfredo and Parra, Francisco and Ruescas, Ana V. and Uriel, Jordi and Garrido, David and Alemany, Sandra},
	month = oct,
	year = {2019},
}

@inproceedings{velasquez_mamma_2026,
	title = {{MAMMA}: {Markerless} {Accurate} {Multi}-person {Motion} {Acquisition}},
	shorttitle = {{MAMMA}},
	url = {https://openaccess.thecvf.com/content/CVPR2026/html/Velasquez_MAMMA_Markerless_Accurate_Multi-person_Motion_Acquisition_CVPR_2026_paper.html},
	language = {en},
	urldate = {2026-11-06},
	author = {Velasquez, Hanz Cuevas and Yiannakidis, Anastasios and Shin, Soyong and Becherini, Giorgio and Höschle, Markus and Tesch, Joachim and Obersat, Taylor and Alexiadis, Tsvetelina and Halilaj, Eni and Black, Michael J.},
	year = {2026},
	pages = {7175--7186},
}

@article{yang_sam_nodate,
	title = {{SAM} {3D} {Body}: {Robust} {Full}-{Body} {Human} {Mesh} {Recovery}},
	language = {en},
	author = {Yang, Xitong and Kukreja, Devansh and Pinkus, Don and Fan, Taosha and Park, Jinhyung and Shin, Soyong and Cao, Jinkun and Liu, Jia-Wei and Ugrinovic, Nicolas and Sagar, Anushka and Malik, Jitendra and Feiszli, Matt and Dollar, Piotr and Kitani, Kris},
}

@inproceedings{keller_hit_2024,
	address = {Seattle, WA, USA},
	title = {{HIT}: {Estimating} {Internal} {Human} {Implicit} {Tissues} from the {Body} {Surface}},
	copyright = {https://doi.org/10.15223/policy-029},
	isbn = {979-8-3503-5300-6},
	shorttitle = {{HIT}},
	url = {https://ieeexplore.ieee.org/document/10657451/},
	doi = {10.1109/CVPR52733.2024.00334},
	language = {en},
	urldate = {2026-11-06},
	booktitle = {2024 {IEEE}/{CVF} {Conference} on {Computer} {Vision} and {Pattern} {Recognition} ({CVPR})},
	publisher = {IEEE},
	author = {Keller, Marilyn and Arora, Vaibhav and Dakri, Abdelmouttaleb and Chandhok, Shivam and Machann, Jürgen and Fritsche, Andreas and Black, Michael J. and Pujades, Sergi},
	month = jun,
	year = {2024},
	pages = {3480--3490},
}

@inproceedings{caggiano_myosuite_2022,
	title = {{MyoSuite}: {A} {Contact}-rich {Simulation} {Suite} for {Musculoskeletal} {Motor} {Control}},
	shorttitle = {{MyoSuite}},
	url = {https://proceedings.mlr.press/v168/caggiano22a.html},
	language = {en},
	urldate = {2026-11-06},
	booktitle = {Proceedings of {The} 4th {Annual} {Learning} for {Dynamics} and {Control} {Conference}},
	publisher = {PMLR},
	author = {Caggiano, Vittorio and Wang, Huawei and Durandau, Guillaume and Sartori, Massimo and Kumar, Vikash},
	month = may,
	year = {2022},
	note = {ISSN: 2640-3498},
	pages = {492--507},
}

@misc{simos_kinesis_2026,
	title = {{KINESIS}: {Motion} {Imitation} for {Human} {Musculoskeletal} {Locomotion}},
	shorttitle = {{KINESIS}},
	url = {http://arxiv.org/abs/2503.14637},
	doi = {10.48550/arXiv.2503.14637},
	urldate = {2026-11-06},
	publisher = {arXiv},
	author = {Simos, Merkourios and Chiappa, Alberto Silvio and Mathis, Alexander},
	month = mar,
	year = {2026},
	note = {arXiv:2503.14637 [cs.RO]},
}

@misc{cotton_kintwin_2025,
	title = {{KinTwin}: {Imitation} {Learning} with {Torque} and {Muscle} {Driven} {Biomechanical} {Models} {Enables} {Precise} {Replication} of {Able}-{Bodied} and {Impaired} {Movement} from {Markerless} {Motion} {Capture}},
	shorttitle = {{KinTwin}},
	url = {http://arxiv.org/abs/2505.13436},
	doi = {10.48550/arXiv.2505.13436},
	urldate = {2026-11-06},
	publisher = {arXiv},
	author = {Cotton, R. James},
	month = may,
	year = {2025},
	note = {arXiv:2505.13436 [cs.CV]},
}

@misc{alvarado_soma_2026,
	title = {{SOMA}: {From} {Surface} {Observations} to {Muscle} {Anatomy}},
	shorttitle = {{SOMA}},
	url = {http://arxiv.org/abs/2606.09246},
	doi = {10.48550/arXiv.2606.09246},
	urldate = {2026-11-06},
	publisher = {arXiv},
	author = {Alvarado, Eduardo and Kim, Emily and Nolte, Gerrit and Runte, Friedemann and Botsch, Mario and Habermann, Marc and Theobalt, Christian},
	month = jul,
	year = {2026},
	note = {arXiv:2606.09246 [cs.CV]},
}

@article{feng_development_2025,
	title = {Development of a three-dimensional muscle-driven lower limb model developed using an improved {CFD}-{FE} method},
	volume = {28},
	issn = {1025-5842, 1476-8259},
	url = {https://www.tandfonline.com/doi/full/10.1080/10255842.2023.2286921},
	doi = {10.1080/10255842.2023.2286921},
	language = {en},
	number = {3},
	urldate = {2026-11-06},
	journal = {Computer Methods in Biomechanics and Biomedical Engineering},
	author = {Feng, Luming and Duan, Qinglin and Lai, Rongwu and Liu, Wenhang and Song, Xiaoshuang and Lyu, Yongtao},
	month = feb,
	year = {2025},
	pages = {314--325},
}

@incollection{lloyd_artisynth_2012,
	address = {Berlin, Heidelberg},
	title = {{ArtiSynth}: {A} {Fast} {Interactive} {Biomechanical} {Modeling} {Toolkit} {Combining} {Multibody} and {Finite} {Element} {Simulation}},
	isbn = {978-3-642-29014-5},
	shorttitle = {{ArtiSynth}},
	url = {https://doi.org/10.1007/8415_2012_126},
	language = {en},
	urldate = {2026-11-06},
	booktitle = {Soft {Tissue} {Biomechanical} {Modeling} for {Computer} {Assisted} {Surgery}},
	publisher = {Springer},
	author = {Lloyd, John E. and Stavness, Ian and Fels, Sidney},
	editor = {Payan, Yohan},
	year = {2012},
	doi = {10.1007/8415_2012_126},
	pages = {355--394},
}

@article{blemker_three-dimensional_2005,
	title = {Three-{Dimensional} {Representation} of {Complex} {Muscle} {Architectures} and {Geometries}},
	volume = {33},
	issn = {1573-9686},
	url = {https://doi.org/10.1007/s10439-005-1433-7},
	doi = {10.1007/s10439-005-1433-7},
	language = {en},
	number = {5},
	urldate = {2026-11-06},
	journal = {Annals of Biomedical Engineering},
	author = {Blemker, Silvia S. and Delp, Scott L.},
	month = may,
	year = {2005},
	pages = {661--673},
}

@article{hunter_vision_2010,
	title = {A vision and strategy for the virtual physiological human in 2010 and beyond},
	volume = {368},
	issn = {1364-503X},
	url = {https://doi.org/10.1098/rsta.2010.0048},
	doi = {10.1098/rsta.2010.0048},
	number = {1920},
	urldate = {2026-11-06},
	journal = {Philosophical Transactions of the Royal Society A: Mathematical, Physical and Engineering Sciences},
	author = {Hunter, Peter and Coveney, Peter V. and de Bono, Bernard and Diaz, Vanessa and Fenner, John and Frangi, Alejandro F. and Harris, Peter and Hose, Rod and Kohl, Peter and Lawford, Pat and McCormack, Keith and Mendes, Miriam and Omholt, Stig and Quarteroni, Alfio and Skår, John and Tegner, Jesper and Randall Thomas, S. and Tollis, Ioannis and Tsamardinos, Ioannis and van Beek, Johannes H. G. M. and Viceconti, Marco},
	month = jun,
	year = {2010},
	pages = {2595--2614},
}

@article{laubenbacher_digital_2024,
	title = {{DIGITAL} {TWINS} {IN} {MEDICINE}},
	volume = {4},
	issn = {2662-8457},
	url = {https://pmc.ncbi.nlm.nih.gov/articles/PMC11102043/},
	doi = {10.1038/s43588-024-00607-6},
	number = {3},
	urldate = {2026-11-06},
	journal = {Nature computational science},
	author = {Laubenbacher, R. and Mehrad, B. and Shmulevich, I. and Trayanova, N.},
	month = mar,
	year = {2024},
	pmid = {38532133},
	pmcid = {PMC11102043},
	pages = {184--191},
}

@misc{li_rlmuscle_2026,
	title = {{RLMuscle}: {Muscle}-{Driven} {Character} {Animation} via {Reinforcement} {Learning}},
	shorttitle = {{RLMuscle}},
	url = {http://arxiv.org/abs/2610.30033},
	doi = {10.48550/arXiv.2610.30033},
	urldate = {2026-11-05},
	publisher = {arXiv},
	author = {Li, Chunlei and Yu, Siyuan and Gao, Yang and Li, Shuai and Yu, Peng and Hao, Aimin and Wang, He},
	month = oct,
	year = {2026},
	note = {arXiv:2610.30033 [cs.GR]},
}

@article{lai_why_2017,
	title = {Why are antagonist muscles co-activated in my simulation? {A} musculoskeletal model for analysing human locomotor tasks},
	volume = {45},
	issn = {0090-6964},
	shorttitle = {Why are antagonist muscles co-activated in my simulation?},
	url = {https://pmc.ncbi.nlm.nih.gov/articles/PMC5989715/},
	doi = {10.1007/s10439-017-1920-7},
	number = {12},
	urldate = {2026-11-04},
	journal = {Annals of biomedical engineering},
	author = {Lai, Adrian K.M. and Arnold, Allison S. and Wakeling, James M.},
	month = dec,
	year = {2017},
	pmid = {28900782},
	pmcid = {PMC5989715},
	pages = {2762--2774},
}

@article{rajagopal_full_2016,
	title = {Full body musculoskeletal model for muscle-driven simulation of human gait},
	volume = {63},
	issn = {0018-9294},
	url = {https://pmc.ncbi.nlm.nih.gov/articles/PMC5507211/},
	doi = {10.1109/TBME.2016.2586891},
	number = {10},
	urldate = {2026-11-04},
	journal = {IEEE transactions on bio-medical engineering},
	author = {Rajagopal, Apoorva and Dembia, Christopher L. and DeMers, Matthew S. and Delp, Denny D. and Hicks, Jennifer L. and Delp, Scott L.},
	month = oct,
	year = {2016},
	pmid = {27392337},
	pmcid = {PMC5507211},
	pages = {2068--2079},
}

@article{de_groote_evaluation_2016,
	title = {Evaluation of {Direct} {Collocation} {Optimal} {Control} {Problem} {Formulations} for {Solving} the {Muscle} {Redundancy} {Problem}},
	volume = {44},
	issn = {0090-6964},
	url = {https://pmc.ncbi.nlm.nih.gov/articles/PMC5043004/},
	doi = {10.1007/s10439-016-1591-9},
	number = {10},
	urldate = {2026-11-04},
	journal = {Annals of Biomedical Engineering},
	author = {De Groote, Friedl and Kinney, Allison L. and Rao, Anil V. and Fregly, Benjamin J.},
	year = {2016},
	pmid = {27001399},
	pmcid = {PMC5043004},
	pages = {2922--2936},
}

@misc{chen_vertex_2024,
	title = {Vertex {Block} {Descent}},
	url = {http://arxiv.org/abs/2403.06321},
	doi = {10.48550/arXiv.2403.06321},
	urldate = {2026-11-04},
	publisher = {arXiv},
	author = {Chen, Anka He and Liu, Ziheng and Yang, Yin and Yuksel, Cem},
	month = jun,
	year = {2024},
	note = {arXiv:2403.06321 [cs.GR]},
}

@misc{noauthor_newton-physicsnewton_nodate,
	title = {newton-physics/newton: {An} open-source, {GPU}-accelerated physics simulation engine built upon {NVIDIA} {Warp}, specifically targeting roboticists and simulation researchers.},
	url = {https://github.com/newton-physics/newton},
	urldate = {2026-11-04},
}

@article{van_criekinge_full-body_2023,
	title = {A full-body motion capture gait dataset of 138 able-bodied adults across the life span and 50 stroke survivors},
	volume = {10},
	copyright = {2023 The Author(s)},
	issn = {2052-4463},
	url = {https://www.nature.com/articles/s41597-023-02767-y},
	doi = {10.1038/s41597-023-02767-y},
	language = {en},
	number = {1},
	urldate = {2026-11-04},
	journal = {Scientific Data},
	author = {Van Criekinge, Tamaya and Saeys, Wim and Truijen, Steven and Vereeck, Luc and Sloot, Lizeth H. and Hallemans, Ann},
	month = dec,
	year = {2023},
	note = {Publisher: Nature Publishing Group},
	pages = {852},
}

@article{mitsuhashi_bodyparts3d_2009,
	title = {{BodyParts3D}: {3D} structure database for anatomical concepts},
	volume = {37},
	issn = {0305-1048},
	shorttitle = {{BodyParts3D}},
	url = {https://doi.org/10.1093/nar/gkn613},
	doi = {10.1093/nar/gkn613},
	number = {suppl\_1},
	urldate = {2026-11-04},
	journal = {Nucleic Acids Research},
	author = {Mitsuhashi, Nobutaka and Fujieda, Kaori and Tamura, Takuro and Kawamoto, Shoko and Takagi, Toshihisa and Okubo, Kousaku},
	month = jan,
	year = {2009},
	pages = {D782--D785},
}

@misc{noauthor_z-anatomymodels--human-anatomy_nodate,
	title = {Z-{Anatomy}/{Models}-of-human-anatomy: {Human} male model},
	url = {https://github.com/Z-Anatomy/Models-of-human-anatomy},
	urldate = {2026-11-04},
}

\end{document}